# AI Agents Replacing Human Players: Application in Game Balancing

Carlos J. Costa
*ISEG (Lisbon School of Economics & Management), Universidade de Lisboa, Lisbon, Portugal*
cjcosta@iseg.ulisboa.pt

Manuela Aparicio
*NOVA Information Management School (NOVA IMS), Universidade NOVA de Lisboa, Lisbon, Portugal*
manuela.aparicio@novaims.unl.pt

João Tiago Aparicio
*Instituto Superior Técnico (IST), Universidade de Lisboa; INESC-ID, Lisbon, Portugal*
joao.aparicio@tecnico.ulisboa.pt

Sofia Aparicio
*Instituto Superior Técnico (IST), Universidade de Lisboa, Lisbon, Portugal*
sofia.aparicio@acm.org

***Abstract*—Testing a game’s difficulty with human players is slow and must be repeated after each change. We investigate whether an artificial agent can stand in for a human player when balancing a game. We build one small agent that plays any game exposed through a simple adapter and apply it to two games with different mechanics: a combat adventure and a trading game. A random profile, a hand-written profile and a profile trained with the cross-entropy method were evaluated on thousands of simulated games. The adventure was won in every game as built, even at random. The trading game was not won once with its road events active, although trained agents earned about ten times more than hand-written rules (median final coins). Estimates of difficulty depended strongly on the agent: with opponents 1.5 times stronger, one profile won 92.5% of games and another none. We conclude that such agents are a useful first filter for balance, provided several agent profiles are reported, but they do not replace testing with players.**

## I. INTRODUCTION

Games used for teaching or research need a suitable level of difficulty. A game that everyone wins, or nobody wins, makes a weak instrument: scores then say little about the player. Testing with people is the usual remedy, but it is slow, and each change to the rules calls for new testers.

Simulation offers an earlier check. An agent is a program that takes the player’s decisions. Run thousands of times, it shows how often a game is won and by what means. This does not replace people, because an agent neither learns a subject nor enjoys a game. It can, however, expose balance problems before people are recruited.

We build one agent for two different browser games: a combat adventure and a trading game. We follow design science research, in which an artifact is built and then evaluated [1]–[3]. The artifact is the agent and the procedure around it. Three research questions guide the work:

- **RQ1.** Can a single agent play games with different mechanics, given only a small adapter for each?
- **RQ2.** Which balance problems does it reveal in the two games?
- **RQ3.** Do the conclusions about difficulty depend on how the agent plays?

## II. RELATED WORK

Our work draws on four lines of research: automated playtesting, learning agents, the use of models to examine a system before it is changed, and gamification. We review each in turn and then position our contribution.

### *A. Automated Playtesting*

Automated playtesting means using programs to play a game to assess its design. Holmgård et al. [4] built “procedural personas”, agents that each stand for a type of player, and showed that they play the same levels in different ways. Their agents use Monte Carlo tree search, which chooses a move by trying out many possible continuations.

de Mesentier Silva et al. [5] extended this idea to contemporary board games, using agents to test their design. Gudmundsson et al. [6] trained a neural network on human play to estimate the difficulty of game levels, and Zook et al. [7] studied how to tune game parameters with fewer playtests, using active learning, which picks the most informative test to run next. Together, these studies show that agents can stand in for human testers in several roles: as player types, as testers of rules and as estimators of difficulty.

### *B. Learning Agents*

These studies suggest that agent behavior matters as much as the number of games played. A learning agent avoids hand-written play rules, which may be weak or biased. Our agent learns with the cross-entropy method [8], which draws many candidate settings at random, keeps the best, and draws again around them. Adding noise to this method has worked well for learning to play Tetris [9]. In contrast to the studies above, our aim is narrower and more practical: a small agent, readable in one file, that a game author or researcher can attach to a new game.

### *C. Models of Systems Before They Change*

Beyond games, models are also used to study cities and transport. Aparicio et al. [10] simulated failures in Lisbon’s public transport, modeled as a network of eight transport modes, to compare how robust each mode is. Aparicio et al. [11] mapped the research themes of transport decarbonization, and González-Mendes et al. [12] reviewed the use of blockchain smart contracts in public transport. These studies concern cities rather than games, but they too use models to examine a system before it is changed in practice.

### *D. Gamification and Agent-Based Modeling*

Gamification, the use of game elements in non-game settings, is a related line of research. Costa et al. [13] reviewed the game elements, mechanics and dynamics used in gamification research, and Costa et al. [14] examined how artificial intelligence can adapt gamified systems to their users. Aparicio et al. [15] showed that gamification influences the use of e-commerce platforms. Agent-based modeling, in which simulated agents interact, has also been used to predict the social and economic impact of generative AI [16].

### *E. Game Balancing and Our Contribution*

Closest to our goal, Volz et al. [17] cast game balancing as an optimization problem and used simulated play, instead of costly playtests with human players, to evaluate card-game decks. Our work differs in three ways. First, a single agent is attached to two games with different mechanics through a small adapter. Second, we compare several agent profiles, namely random, hand-written and learned, rather than relying on one. Third, we report how the conclusions about difficulty change with the agent that plays.

## III. THE AGENT

The agent never reads the rules of a game. It only sees, at each moment, a list of legal actions, each described by a few numbers. These numbers are called features, for example “health left” or “profit per relic if sold here”.

A separate adapter translates each game into this form. One full game, from start to end, is an episode:

1. The adapter offers the legal actions and their features.
2. The agent picks one action.
3. The adapter applies the game’s rules and offers the next actions.
4. At the end, it returns the outcome and a fitness score, a single number saying how good the game was.

The same loop is used by three agent profiles, which are summarized in Table I.

TABLE I
AGENT PROFILES

| Profile | How it chooses | Game knowledge used |
| --- | --- | --- |
| Random | Any legal action, with equal chance | None |
| Expert | Fixed rules written by hand (e.g. heal when health is low) | Rules in the adapter |
| Learned | Highest score, where score = sum of weight × feature | Features only; weights are learned |

The weights of the learned agent say how much each feature counts. Training starts with no preference. In each generation, 150 random variants of the weights play the same 12 games. The 15 with the best mean fitness define where the next variants are drawn.

The core of the agent is short and is shown below in Python.

```python
class LearnedAgent:
  def __init__(self, weights): self.w = weights
  def choose(self, decision):
    scores = [sum(self.w.get(k, 0.0) * v for k, v in
features.items())
         for _, features in decision.actions]
    return scores.index(max(scores))

def play(game, agent, seed):
  g = game(seed) # a generator that yields decisions
  decision = next(g)
  try:
    while True:
      decision = g.send(agent.choose(decision))
  except StopIteration as end:
    return end.value     # outcome and fitness
```

The same code serves both games. What differs is the adapter, including which features it offers, and that choice is where the author’s knowledge of each game enters.

## IV. THE TWO GAMES

Both games run in a web browser and are written in HTML, CSS and JavaScript.

TABLE II
THE TWO GAMES

| | Keys of Lisbon | The Relic Road |
| --- | --- | --- |
| Genre | Exploration and duels | Trading and survival |
| Goal | Enter São Jorge Castle | Hold 1,500 libras (starting with 100) within 90 days |
| Decisions | Whom to face; strike, heavy blow, shield or potion | Buy, sell, travel, rest, preach, upgrade, respond to events |
| Chance | Damage dealt and received | Prices, events on the road and their results |
| Progress | Keys open landmarks, which add strength | Coins and upgrades |
| Adapter | Rules ported to Python; map walking left out | Whole game script ported to Python |

In Keys of Lisbon, six keepers have rising health (30 to 150) and attack (5 to 23). Beating one yields a key, and the matching landmark raises strength. Roaming bandits can be fought repeatedly, each victory adding one point of strength.

In The Relic Road, the player is a muleteer around 1290 who trades relics between 14 towns. Buying raises the local price by 2.5% per relic and selling lowers it by 4.5%. Each day of travel has a 30% chance of an event, such as thieves or a toll collector.

We checked each Python version against the original. For Keys of Lisbon, 20,000 combat turns gave identical results. For The Relic Road, 1,000 complete games were replayed in the original HTML file. All 38,267 compared states were identical.

## V. EXPERIMENTAL DESIGN

Unless stated otherwise, each trained or fixed agent was evaluated on 10,000 games. A seed is the number that fixes a game’s random events. Evaluation seeds were never used in training. Learned agents were trained three times with different seeds, to see whether results repeat.

TABLE III
EXPERIMENTS

| Experiment | Game version | Agents |
| --- | --- | --- |
| Baseline | Both games as built | Random, expert, learned |
| Harder opponents | Keys of Lisbon, opponent health and attack × 1.0 to 2.5 | Random, expert (3,000 games each); learned at × 2.0 |
| No events | The Relic Road without road events | Learned |

Fitness was defined per game. In Keys of Lisbon, it rewards winning (1,000) and each landmark entered (100), and penalizes turns (0.5) and defeats (5). In The Relic Road it rewards winning (2,000), the largest sum of coins held, part of the final coins (0.2) and each day survived (1).

Training used 150 candidates, 15 retained and 12 games per candidate. It ran for 60 generations on Keys of Lisbon (100 for the harder version) and 250 on The Relic Road. A game stopped after 30 defeats or 600 turns (Keys of Lisbon), or 600 town decisions (The Relic Road).

## VI. RESULTS

Keys of Lisbon was won in every baseline game, while The Relic Road was not won once with road events active.

### *A. Keys of Lisbon*

Ranges show the three training runs.

TABLE IV
RESULTS FOR KEYS OF LISBON

| Agent | Games won | Mean combat turns | Mean defeats | Mean bandit fights |
| --- | --- | --- | --- | --- |
| Random | 100% | 85 | 4.3 | 3.0 |
| Expert | 100% | 37 | 0.0 | 0.0 |
| Learned | 100% | 25–26 | 0.01–0.10 | 0.0 |
| Learned, opponents × 2.0 | 100% | 69–74 | 0.5–0.8 | 10–12 |

With stronger opponents, the two fixed profiles gave very different pictures of difficulty:

TABLE V
KEYS OF LISBON WITH STRONGER OPPONENTS

| Opponent health and attack | Random: games won | Expert: games won |
| --- | --- | --- |
| × 1.0 | 100% | 100% |
| × 1.5 | 92.5% | 0% |
| × 2.0 | 8.6% | 0% |
| × 2.5 | 1 game in 3,000 | 0% |

The expert failed because it follows a fixed order and fights a bandit only after a defeat. The random agent fought bandits often by chance and so grew stronger. At × 2.0 the learned agents won every game by fighting 10 to 12 bandits first.

### *B. The Relic Road*

TABLE VI
RESULTS FOR THE RELIC ROAD

| Agent (10,000 games each) | Games won | Median peak coins | Median final coins | Highest final coins | Died |
| --- | --- | --- | --- | --- | --- |
| Random | 0 | 102 | 12 | 183 | 21.3% |
| Expert | 0 | 215 | 29 | 415 | 0.5% |
| Learned<br>(3 runs) | 0 | 516–549 | 309–384 | 1,258 - 1,410 | 8.2 - 12.3% |
| Learned, no events<br>(3 runs) | 0, 1, 0 | 451 - 619 | 273 - 477 | 800 - 1,542 | 4.3 - 6.1% |

The median is the middle value when all games are ordered. The learned agents ended with about ten times the median coins of the expert. Even so, none reached 1,500 libras with events active.

Without events, one agent won one game in 10,000. Removing events therefore helped, but did not make the goal attainable in practice.

In all three runs with events, the learned agent preached in town to raise prices, about 7 to 8 times per game. It never bought an upgrade and never took the goat track.

## VII. DISCUSSION

### *A. Answers to the Research Questions*

RQ1 asked whether a single agent can play games with different mechanics, given only a small adapter for each. It can: the same agent code played a combat game and a trading game, each connected through its own adapter. The effort therefore moves to the adapter, which must reproduce the rules of the game and define the features offered to the agent. Verifying the port against the original game, as was done here, is essential, because an error in the port would invalidate any conclusion about balance.

RQ2 asked which balance problems the agent reveals. It revealed opposite problems. Keys of Lisbon is too easy as built, since even random play won every game. The Relic Road, in contrast, is very hard: trained agents did not reach the goal in 30,000 games with road events active. These agents never bought an upgrade and never took the goat track, which suggests that these options do not pay off. However, an agent neglecting an option does not prove that the option is ineffective.

RQ3 asked whether conclusions about difficulty depend on how the agent plays. They depend on it strongly. With opponents 1.5 times stronger in Keys of Lisbon, the random profile won 92.5% of games, whereas the expert profile won none. In The Relic Road, the highest final holding reached by the expert profile was 415 coins, which, taken alone, would suggest a low ceiling, whereas the learned agents exceeded 1,200 coins.

### *B. Relation to Previous Studies*

Our results agree with Holmgård et al. [4], who showed that personas with different utilities play the same levels in different ways. Our random, expert and learned profiles also gave very different pictures of the same game: with opponents 1.5 times stronger in Keys of Lisbon, the random profile won 92.5% of games and the expert profile none. The two studies differ in what the agents represent. The personas in [4] stand for types of human player, whereas our profiles differ in how much game knowledge they use. Our results therefore extend [4]: the profile changes not only the style of play but also the diagnosis of difficulty.

Volz et al. [17] found that automatic balancing with simulated play is feasible for a card game. Our results support this for a combat game and a trading game, where simulation exposed opposite problems. They also add a caution: a single agent can make a game look easy or hard. As for learning, our results are consistent with the success of the noisy cross-entropy method on Tetris [9]. A weighted sum over hand-chosen features raised the median final coins in The Relic Road about ten times above hand-written rules, but it could not express long plans and did not win.

Other studies address aspects that ours does not. Zook et al. [7] used active learning to reduce the number of playtests needed to tune game parameters, whereas we run thousands of simulated games per configuration. The two approaches are complementary: our agent could flag that a game is too easy or too hard, and a method such as theirs could then tune its parameters with few additional tests. Gudmundsson et al. [6] trained agents on human play to estimate difficulty in a way that is closer to people. Our agents learn from fitness alone, so their estimates may differ from those of human players, and comparing them with human play, as in [6], is a natural next step. Like de Mesentier Silva et al. [5], we use agents to test the design of games, but our agent needs only a small adapter for each game.

### *C. Practical Recommendations*

These findings lead to three recommendations for authors who use simulation to test game balance. First, difficulty should be reported by agent profile and never as a single number. Second, at least one agent that learns should be included, so that weak hand-written rules are not mistaken for a hard game. Third, the result that no agent won should be treated as evidence of difficulty and not as proof that winning is impossible.

### *D. Limitations and Future Work*

This study has five limitations, each of which points to future work. First, no human played under observation, so the study measures neither learning, enjoyment nor usability, and the difficulty estimated by the agents has not been checked against human players. Future work should compare the agents’ choices and results with those of people. Second, the learned agent scores each action with a weighted sum of features, which cannot express long plans, so stronger learning methods may win where it did not. Future work should test such methods and tune The Relic Road until trained agents win some of the time. Third, the features were chosen by hand by the authors, and the agent can only learn from the numbers that the adapter offers. A different set of features could therefore change what the agent learns and the conclusions drawn from it, so alternative feature sets should be compared. Fourth, the adapter for Keys of Lisbon leaves out walking on the map, including chance meetings with bandits, so that part of the game was not simulated. Extending the adapter and verifying it against the original game would remove this gap. Fifth, only two small games were studied, which limits the generality of the findings. Future work should apply the procedure to games by other authors and of other genres.

## VIII. CONCLUSION

This study asked whether an artificial agent can stand in for a human player when balancing games. A single small agent, connected to two games through an adapter, revealed opposite balance problems before any human tester was recruited: Keys of Lisbon proved too easy and The Relic Road too hard, and in both cases the diagnosis depended on the agent profile used. Simulation is therefore a useful first filter for game balance, provided that several agent profiles are reported, but it does not replace testing with players. Future work should tune The Relic Road until trained agents win some of the time, compare the agents’ choices with those of human players, and apply the procedure to games by other authors.